\documentclass{isprs} % isprs class modified 23-04-2019 (Dennis Wittich)
\usepackage{subfigure}
\usepackage{setspace}
\usepackage{geometry} % added 27-02-2014 Markus Englich
\usepackage{epstopdf}
\usepackage[labelsep=period]{caption}  % added 14-04-2016 Markus Englich - Recommendation by Sebastian Brocks
\usepackage[american]{babel}
\usepackage[hang]{footmisc}
\usepackage{natbib}
\usepackage{graphicx}
\usepackage{booktabs}
\usepackage{tabularx}
\usepackage{array}
\usepackage{amsmath}
\usepackage{amssymb}

\usepackage{url}

\usepackage{soul}

\newcommand{\checked}[1]{#1}%{\begingroup\sethlcolor{green!20}\hl{#1}\endgroup}
\newif\ifdraftnotes
\draftnotestrue
\newcommand{\info}[1]{}%{\ifdraftnotes\par\smallskip{\raggedright\noindent\textit{\textbf{#1}}\par}\smallskip\fi}

\newcommand{\formulanote}[1]{}
\newcommand{\resolvednote}[1]{}
\newcommand{\relevance}[1]{}%{\ifdraftnotes\par{\footnotesize\color{gray}\noindent\textit{Relevanz: #1}\par}\fi}

\usepackage[T1]{fontenc}
\usepackage[utf8]{inputenc}
\usepackage{mathtools,xcolor,microtype}
\usepackage{colortbl}
\usepackage{hyperref}
\usepackage{placeins,dblfloatfix}
\hypersetup{colorlinks=true,linkcolor=blue!45!black,citecolor=blue!45!black,urlcolor=blue!45!black}
\definecolor{sensorblue}{HTML}{266B99}
\definecolor{lasered}{HTML}{BD4538}
\definecolor{cleargreen}{HTML}{268B45}
\newcommand{\compactpanels}{\setlength{\subfigtopskip}{1pt}\setlength{\subfigbottomskip}{1pt}\setlength{\subfigcapskip}{1pt}}
\newcommand{\Htf}[2]{{}^{\mathrm{#1}}\mathbf H_{\mathrm{#2}}}
\newcommand{\pframe}[1]{{}^{\mathrm{#1}}\mathbf p}
\newcommand{\phframe}[1]{{}^{\mathrm{#1}}\bar{\mathbf p}}
\newcommand{\mm}{\,\mathrm{mm}}
\newcommand{\px}{\,\mathrm{px}}

\DeclareMathOperator{\clip}{clip}

\begin{document}
\title{Low-Cost Laser-Line Sensing for small-Obstacle Detection\\and metric Localization on mobile Robots}
\date{}
\author{Jan Andre Rudolph, Kaya Erbil, Markus Ulrich}
\address{Machine Vision Metrology (MVM),\\Institute of Photogrammetry and Remote Sensing (IPF),\\
Karlsruhe Institute of Technology (KIT),\\
Englerstr. 7, 76131 Karlsruhe, Germany\\
\{jan.rudolph,markus.ulrich\}@kit.edu, kaya.erbil@student.kit.edu}
\abstract{\checked{Small obstacles on industrial floors can damage tools and sensors of mobile robots operating only a few millimeters above the surface. We investigate a low-cost color-camera and line-laser sensing head for image-based obstacle detection and localization in the coordinate system of an external laser tracker. Our preprocessing method forms a response image designed to retain weak laser-line segments while preserving obstacle-induced interruptions and deformations. For measuring the lase-line in the image, We compare Gaussian-derivative ridge extraction and intensity-weighted center-of-gravity extraction on this response as well as on the raw red channel. On 83 realistic test images, preprocessing reduces the image-level error rate from $34.9\%$ and $55.4\%$ to $12.0\%$ for both extraction principles. Laboratory detection of a $0.8\mm$-high probe demonstrates sensitivity below the application's few-millimeter clearance. Separate reference experiments yield RMSEs of approximately $1.0\mm$ normal to a wall and $1.0$--$2.3\mm$ laterally. Preprocessing improves weak-line continuity, although very dark images illustrate its limits as the laser signal approaches the noise level. The results support sensitive image-based detection followed by approximate metric localization for low-clearance applications.}}

\maketitle

% Results: verified existing outputs dated 13 October 2026, metadata 5cedc4b.
% No detection or HALCON rerun was performed for this manuscript revision.

\begin{figure*}[tbp]
\centering
\subfigure[Robot and projected laser line]{\includegraphics[width=.49\textwidth]{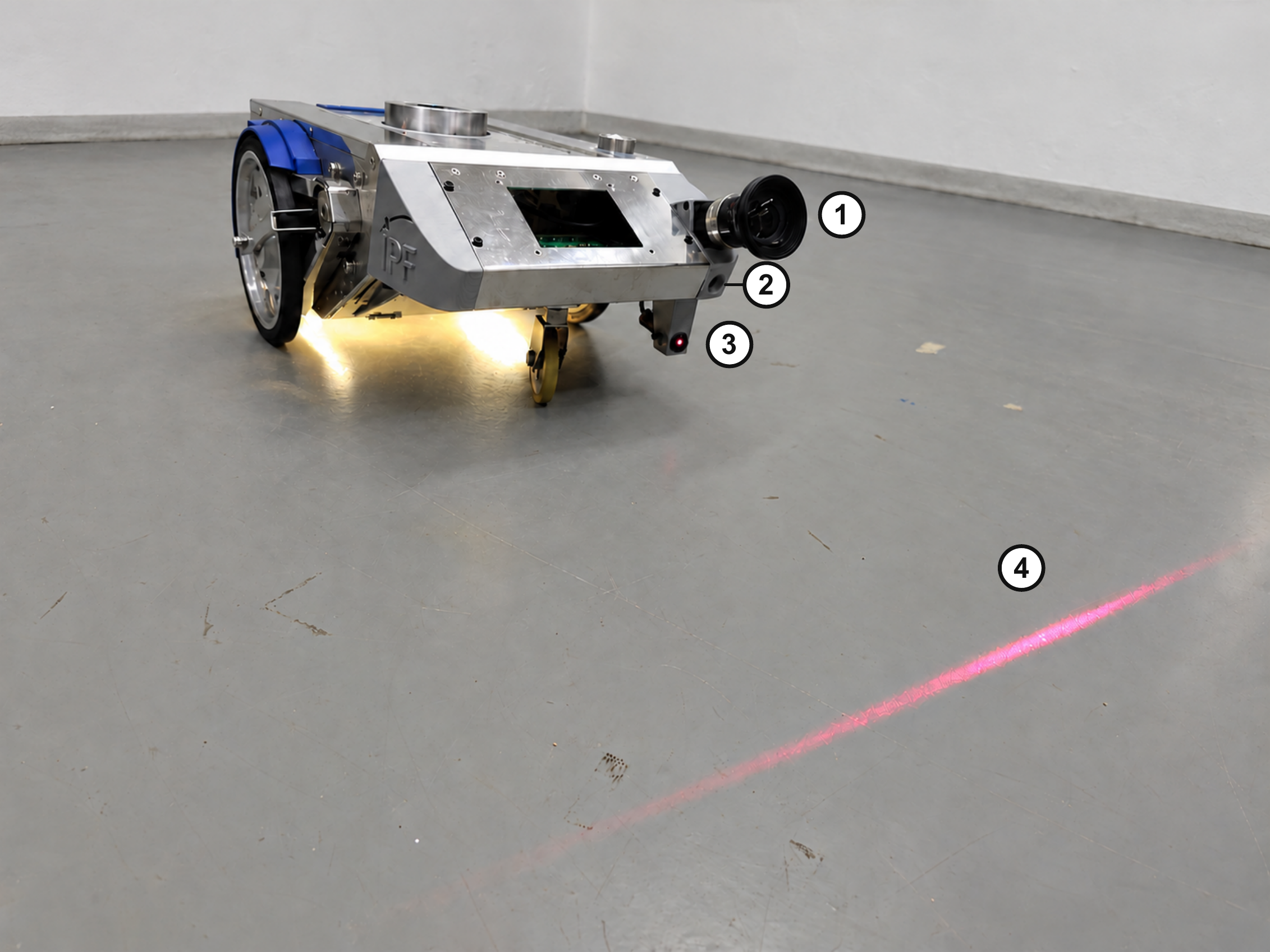}}\hfill
\subfigure[Sensing components]{\includegraphics[width=.49\textwidth]{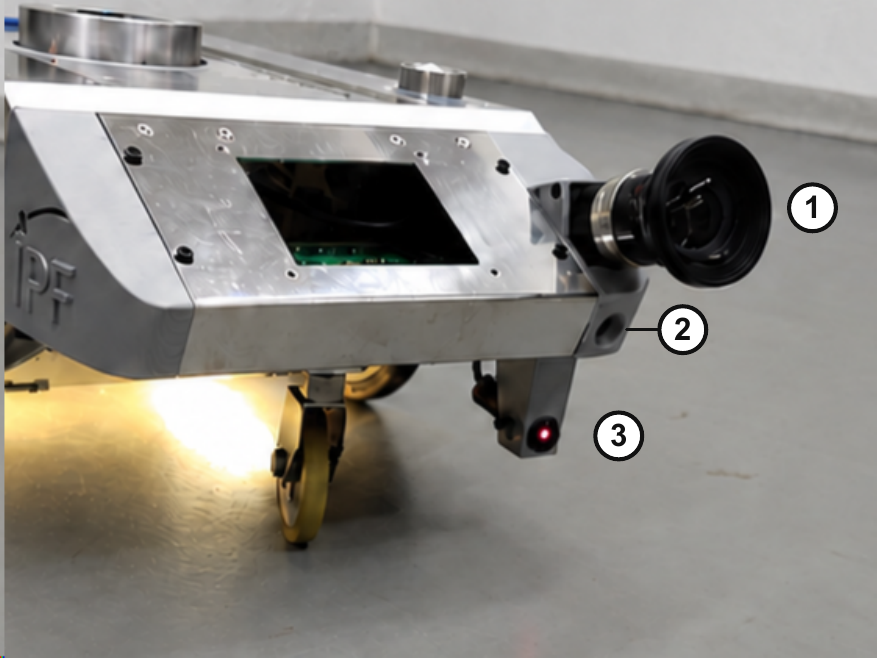}}
\caption{\textbf{Robot overview and sensing head.} (1) front reference camera, (2) Raspberry Pi camera, (3) line-laser projector, and (4) projected laser line. Photographs retouched for illustration only.}
\label{fig:setup}
\end{figure*}

\section{Introduction}
\label{sec:introduction}

\info{Bodennahe Werkzeuge schuetzen}
\checked{Mobile robots that mark or inspect floors with high accuracy may carry tools and sensors only a few millimeters above the floor's surface. Small foreign objects can damage these components. Detecting obstacles of about one millimeter high, or smaller, can provide additional clearance margin before a low-mounted device reaches them.}

\info{RITA und vorhandene Referenz}
\checked{This work addresses this task on RITA (Figure~\ref{fig:setup}), a mobile platform developed for industrial-floor measurement and precise marking }\citep{Naab2026FloorMarking,RITARobotics}.\checked{ Its marking unit operates only a few millimeters above the floor.} \checked{We investigate even smaller objects to provide a margin below that requirement and to explore the suitability of the approach for smaller clearances. RITA already uses external metrology: a laser tracker measures the robot's position, and its heading relates onboard observations to the tracker coordinate system. Previous work establishes camera-to-robot calibration and the front-camera reference used for floor measurements} \citep{RudolphHaitzUlrich2026,Rudolph2026Forum}. \checked{In this work, an additional obstacle-sensing camera and a laser line projector are mounted on the robot.}

\info{Kostenguenstiger Sensorkopf}
\checked{Active triangulation is attractive because a camera and a line laser can form an inexpensive sensing head using readily available components. Their calibrated geometry converts an image position on the projected line into a metric point. A single image observes one illuminated cross-section. The coverage of a wider floor area requires robot motion and a suitable temporal and spatial sampling.}

\section{Related Work and Problem Formulation}

\info{Etabliertes Messprinzip}
\checked{Low component cost is an established feature of camera--laser obstacle sensors.} \citet{Ilstrup2008} \checked{described a low-cost, low-power structured-light obstacle detector.} \citet{Fu2012} \checked{developed an active triangulation scanner for miniature mobile robots.} \citet{Akamine2022} \checked{used a monocular camera and a line laser to measure obstacle distance in a darkroom, and} \citet{Mitsuhashi2024} \checked{addressed feature-point extraction for obstacle geometry with a camera--laser arrangement. Laser-marker systems have also been investigated for cost-efficient obstacle detection and measurement in sewer robots} \citep{Usinskis2025}. \checked{These studies establish the practicality of the sensing principle. Our focus is on weak-line preprocessing for detecting small floor obstacles with a low-cost sensing head and subsequently localizing them in an existing tracker-referenced robot system.}

\info{Detektion vor metrischer Lokalisation}
\checked{Detecting a small object and determining its absolute position require different levels of precision. Thresholding reconstructed heights would introduce camera, laser-plane, and robot-pose errors into the detection decision. In our laboratory measurements, absolute coordinate errors are larger than the smallest detected probes. We therefore detect local interruptions, deformations, or displacement in the laser-line image and subsequently reconstruct metric positions of the detected obstacle. Consequently, sub-mm detectability does not require sub-mm absolute localization accuracy.}

\info{Schwache Linien, echte Luecken}
\checked{The practical challenge is to reliably retain weak portions of the projected laser line across diverse environments, despite variations in lighting, surface properties, and reflections. A short exposure is crucial for a moving robot, but weakens the recorded laser signal. Intensity also varies along the projected line, which is caused by the line-generating optics: Powell lenses redistribute a Gaussian beam to produce a more uniform line} \citep{LaserlineOpticsGuide}. \checked{Normalization can help retain dimmer line regions, but must preserve the interruptions and deformations that indicate obstacles. When the laser signal approaches the level of background fluctuations, stronger filtering can suppress spurious detections, but also increases the risk of missing small obstacles.}

\info{Response und Extraktion trennen}
\checked{We distinguish image preprocessing, which constructs a scalar} \emph{response image},\checked{ from the subsequent extraction of line positions in that image.} \citet{Shi2021StripeCharacteristics} \checked{study illumination and material effects on laser stripes and combine RGB channels before center extraction. Their work illustrates why the input signal and the subsequent center estimator should be considered separately. Our preprocessing method combines mild Gaussian smoothing, a soft spatial band around the expected line, and channel-wise column normalization smoothed across columns. It is designed to enhance weak line segments while preserving genuine gaps. We evaluate its effect using two established extraction principles: Gaussian-derivative ridge localization} \citep{Steger1998Lines}\checked{ and intensity-weighted center-of-gravity estimation} \citep{FisherNaidu1996}. \checked{Both methods are applied to the raw image (\emph{Raw-Gauss}, \emph{Raw-CoG}) and the preprocessed response (\emph{Resp-Gauss}, \emph{Resp-CoG}). Learning-based segmentation and denoising offer alternative approaches for difficult stripe images} \citep{Zhao2020,Liu2026DistanceAware}.%\checked{ The present comparison concerns fixed preprocessing and two conventional extractors, without claiming a runtime or accuracy advantage over learned methods.}
\resolvednote{Author: Is response image first mentioned here after the abstract? Resolution: yes; the term is defined and italicized at its first main-text occurrence.}

\info{Nahe Vorarbeit}
\checked{A particularly close approach is the near-field perception framework of} \citet{shih2025nearfieldperceptionsafetyenhancement}. \checked{It combines the detection of laser-line interruptions for binary obstacle sensing, line displacement for height estimation, and an additional learned object-recognition stage. Interruption and displacement cues thus already have direct precedent in mobile robotics. In this work, however, the focus is on small floor obstacles, preservation of weak line segments, and subsequent localization in a tracker-referenced system.}

\info{Beitraege dieser Untersuchung}
\checked{Our contributions are:}
\begin{enumerate}
\item \checked{a preprocessing response designed to retain weak laser-line segments while preserving obstacle-induced interruptions and deformations;}
\item \checked{a comparison of two established line extractors with and without preprocessing, separating detection errors, small-probe detectability, weak-line continuity, and metric localization accuracy;}
\item \checked{integration of a low-cost sensing head into an existing robot and tracker reference for image-based detection followed by metric localization.}
\end{enumerate}

% !TEX root = ../main.tex
\begin{figure*}[!t]
\centering\compactpanels
\subfigure[Smoothed input image: $J_c$]{\includegraphics[width=.48\textwidth]{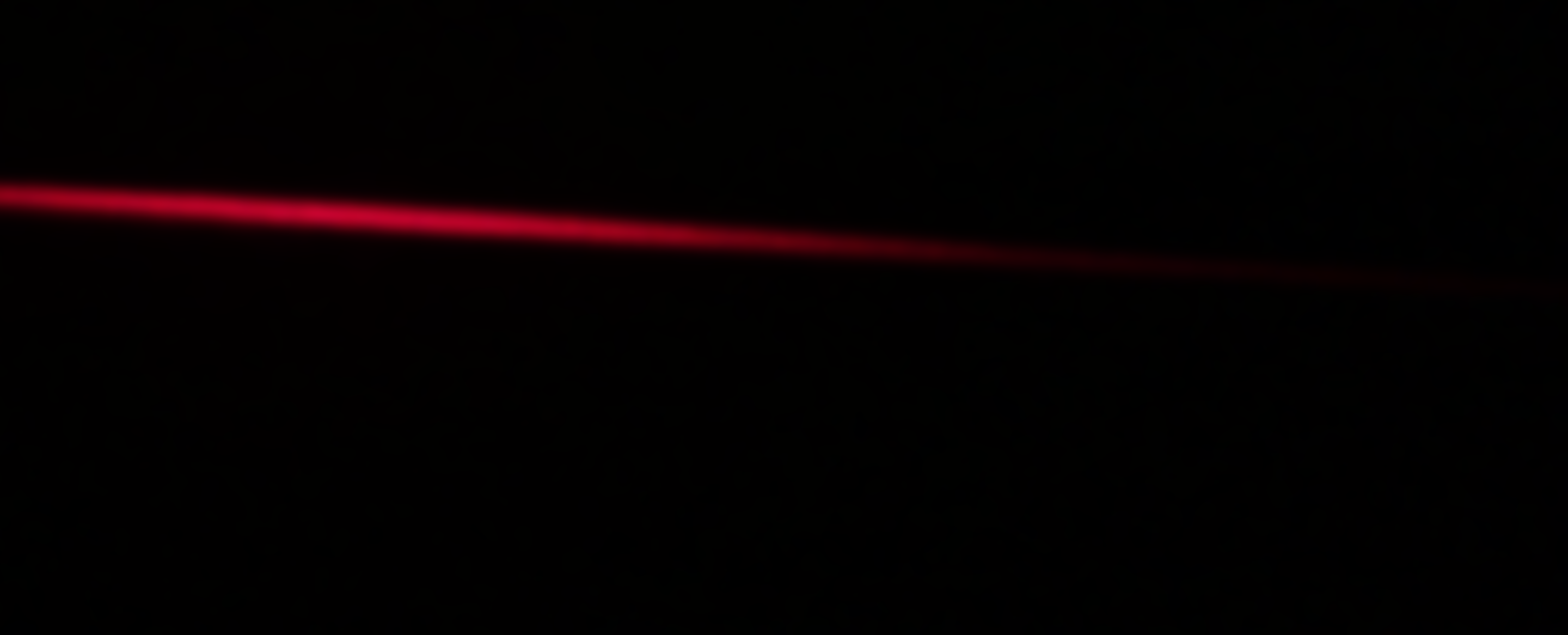}}\hfill
\subfigure[Gaussian band: $B$]{\includegraphics[width=.48\textwidth]{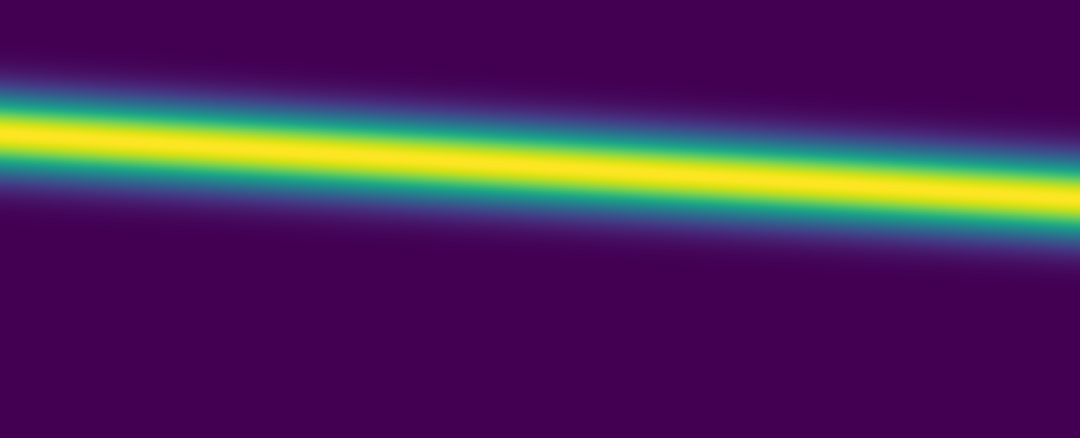}}\par
% Both profiles are constant vertically; compress only their display height.
\subfigure[Horizontal Gaussian kernel: $g_{\sigma_x}$]{\includegraphics[width=.48\textwidth,height=\baselineskip]{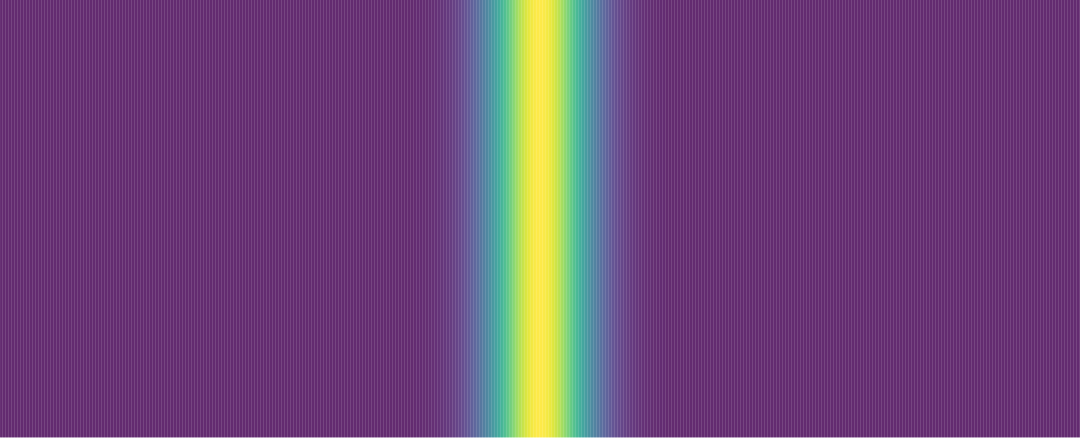}}\hfill
\subfigure[Smoothed red-channel maxima]{\includegraphics[width=.48\textwidth,height=\baselineskip]{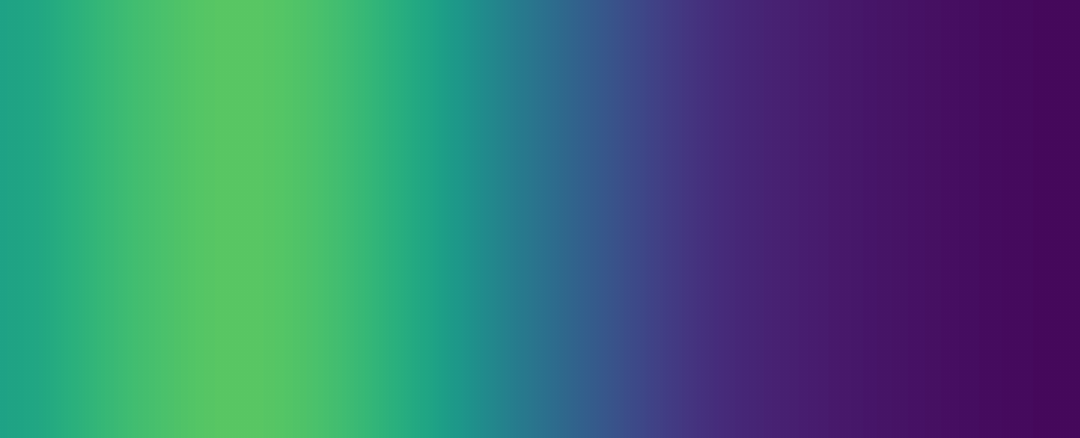}}\par
\subfigure[Normalized channels: $N_c$]{\includegraphics[width=.48\textwidth]{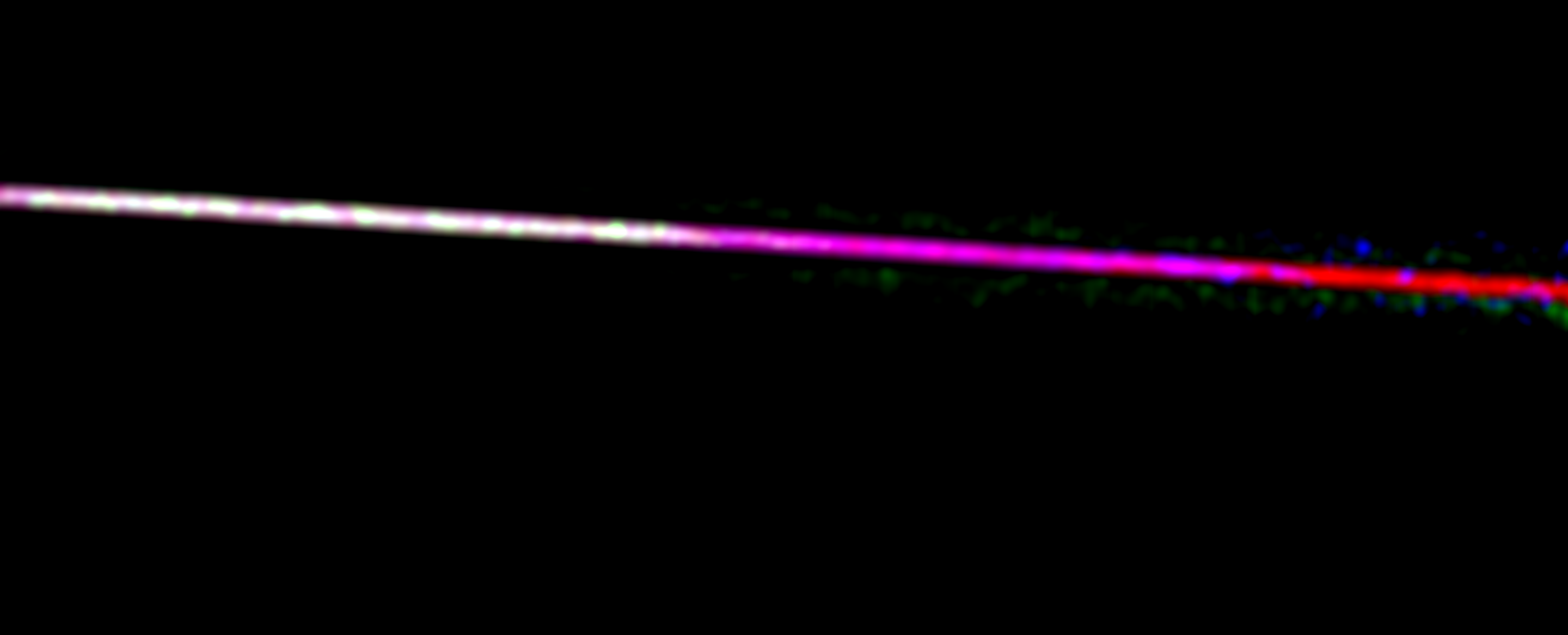}}\hfill
\subfigure[Final response: $S$]{\includegraphics[width=.48\textwidth]{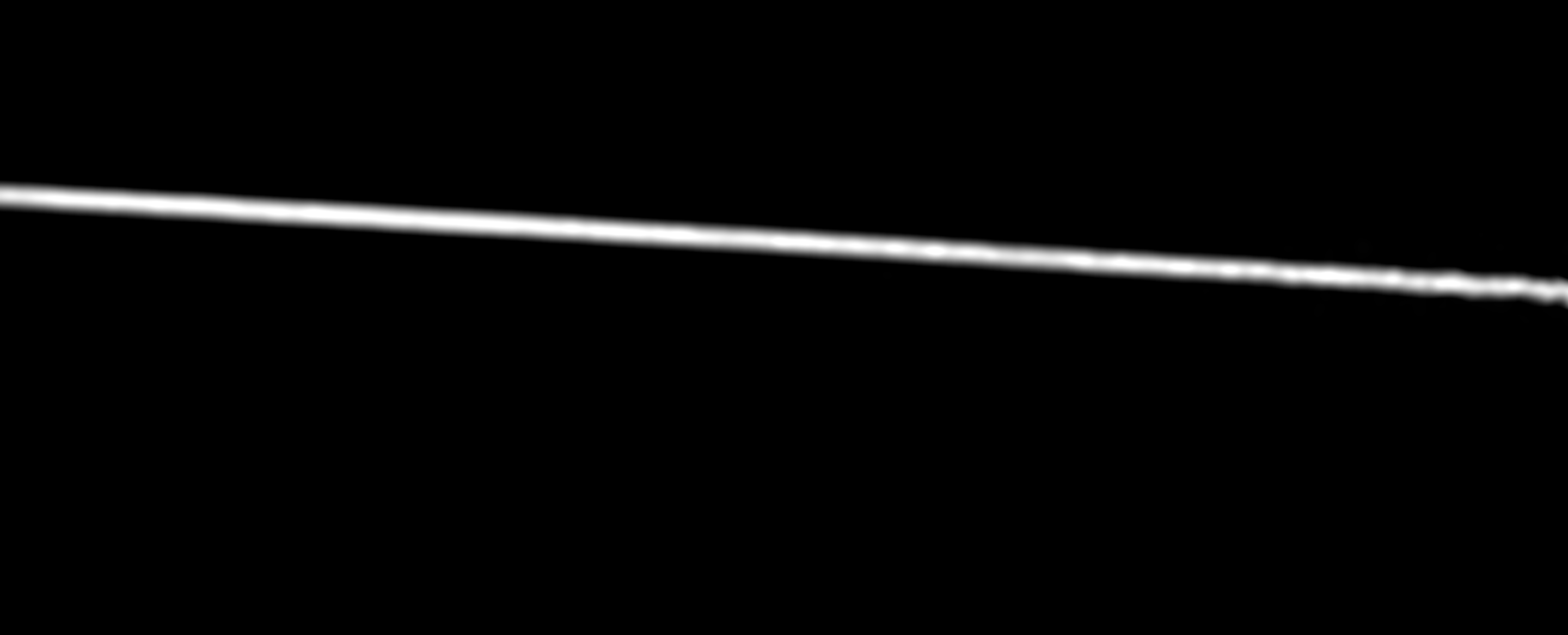}}
\caption{\textbf{Preprocessing of a darkened clear scene.} Parameters are $\sigma=10\px$, $\sigma_b=72\px$ and $\sigma_x=100\px$. Profiles (c,d) are displayed as narrow strips spanning the ROI width. The kernel (c) is centered and scaled to unit peak for display; convolution uses unit-sum weights. Panel (d) shows $P_R(x)/255$. Purple and yellow denote zero and one in (b--d). The response preview (f) is clipped to 0--255; numerical processing retains its full range.}
\label{fig:gaussianband}
\end{figure*}

\section{Method}
\label{sec:method}
\subsection{Input and Preprocessing}

\label{sec:notation}
\label{sec:response}
\info{Bild und Koordinaten}
\checked{The input is a color image of a red laser line, restricted to a rectangular region of interest (ROI). We use local pixel coordinates $\mathbf u=(x,y)^\top \in \{0,\ldots,W-1\}\times\{0,\ldots,H-1\}$, with column $x$, row $y$, ROI width $W$ and height $H$. The raw input channel values are $I_c(x,y)\in[0,255]$ for red, green and blue, $c\in\{R,G,B\}$.}
\resolvednote{ROI-Ursprung erst bei der metrischen Rekonstruktion erlaeutert; Wiederholung hier entfernt.}

\paragraph{Smoothing}
\info{Feine Schwankungen daempfen}
\checked{Let $G_\sigma$ be a normalized isotropic Gaussian kernel with standard deviation $\sigma$ pixels, and let $*$ denote convolution. The smoothed channels are}
\begin{equation}
 J_c=G_\sigma*I_c .
 \label{eq:smoothing}
\end{equation}
\checked{Gaussian smoothing attenuates fine-scale noise artifacts} \citep{Lindeberg1994ScaleSpace}; Figure~\ref{fig:gaussianband} \checked{(a) shows the result. }

\paragraph{Soft spatial prior}
\info{Grobe Linie schaetzen}
\checked{For each column, the row $\hat y(x)$ of maximum smoothed red-channel intensity $J_R$ is determined and assigned a weight $q(x)$ equal to its positive intensity difference from the column mean. A line $y=a_0x+b_0$ is fitted to these positions by weighted least squares using $q(x)$ as weights, excluding zero-weight columns} \citep{NISTWeightedLeastSquares}.

\info{Entfernten Hintergrund abschwaechen}
\checked{The smoothed channels are then weighted by a Gaussian band
around the fitted line:}
\begin{align}
 B(x,y)&=\exp\!\left[
 -\frac{(y-a_0x-b_0)^2}{2\sigma_b^2(1+a_0^2)}
 \right],\\
 \qquad W_c(x,y)&=B(x,y)J_c(x,y).
 \label{eq:band}
\end{align}
\checked{Assuming that the laser trace is approximately straight overall, the band} (Figure~\ref{fig:gaussianband}(b)) \checked{suppresses responses far from the coarse line without imposing a hard boundary. This ensures that the normalization of the red-channel is mainly influenced by the laser signal and less by the distant background, provided that the coarse fit follows the trace. Unlike the distance-based Gaussian loss weighting of }\citet{Liu2026DistanceAware}, \checked{our band directly weights
the smoothed image channels.}

\paragraph{Column normalization}
\info{Skala entlang der Linie}
\checked{For each weighted channel $W_c$, let $L_c(x)$ be the 95th percentile over the rows of column $x$, and $M_c(x)$ its maximum. A unit-sum one-dimensional Gaussian $g_{\sigma_x}$ with standard deviation $\sigma_x$ pixels smooths this maximum along columns, denoted by $*_x$:}
\begin{equation}
 \begin{aligned}
    P_c=g_{\sigma_x}*_x M_c.
 \end{aligned}
 \label{eq:profiles}
\end{equation}
\info{Schwache Segmente erhalten}
Figures~\ref{fig:gaussianband}(c,d) \checked{show the horizontal kernel and the smoothed red-channel maxima, respectively. Each channel is normalized using its column-wise 95th percentile as the lower cutoff and its horizontally smoothed column maximum as the scaling reference:}
\begin{equation}
N_c(x,y)=255\cdot\clip_{[0,1]}\!\left(
\frac{W_c(x,y)-L_c(x)}{P_c(x)-L_c(x)}
\right).
 \label{eq:normalization}
\end{equation}
\checked{In implementation, the denominator is bounded below by one channel-value unit to avoid division by zero and limit amplification. The normalization aims to make weak laser-line segments usable despite intensity variations along the trace. Smoothing the column maxima in} Eq.~(\ref{eq:profiles}) \checked{ties the normalization scale to neighboring columns, helping retain local signal reductions and interruptions instead of independently amplifying each weak column to its own maximum. The normalized image is shown in} Figure~\ref{fig:gaussianband}(e).

\paragraph{Channel combination}
\info{Farbkanaele kombinieren}
The final scalar response is
\begin{equation}
 S=N_R+\alpha(N_G+N_B),\qquad \alpha=0.01.
 \label{eq:response}
\end{equation}
Figure~\ref{fig:gaussianband}(f) \checked{shows the response image. The red channel receives the largest weight. The small green and blue contributions can distinguish response values where $N_R$ reaches the clipping limit. Their inclusion is motivated by the observation that the recorded green and blue channels can retain intensity-profile information when the recorded red response saturates} \citep{Shi2021StripeCharacteristics}.

\FloatBarrier

\subsection{Line Extraction}
\label{sec:alarm}
\info{Zwei etablierte Extraktoren}
\checked{We compare Gaussian-derivative ridge localization} \citep{Steger1998Lines} \checked{and intensity-weighted center-of-gravity (CoG) estimation} \citep{FisherNaidu1996}, \checked{each applied to the response $S$ or the raw red channel $I_R$. These combinations are denoted Resp-Gauss, Raw-Gauss, Resp-CoG and Raw-CoG. We use the HALCON implementations of both methods} \citep{MVTecHALCON2511-misc}. \checked{Let $\mathcal E$ denote the extracted line. It represents the geometry, on which all subsequent steps are based on.}

\subsection{Obstacle Detection}
\info{Drei geometrische Hinweise}
\checked{An interruption, a local orientation change, or a displacement of the extracted line $\mathcal E$ indicates a possible obstacle. These image-based cues provide the detection decision before metric reconstruction.}

\paragraph{Interruption}
\info{Fehlende Linienabschnitte}
\checked{An interruption is detected when at least one ROI column has no support from the extracted line $\mathcal E$} (Figure~\ref{fig:selectedexamples}(c,f))\checked{. For contours, support is determined by intersection with the column's pixel cell; for CoG extraction, by the presence of a profile center.}

\paragraph{Deformation}
\info{Lokale Richtungswechsel}
\checked{A sliding windows with a width of 150 columns and a stride of 50 columns is moved across the $2880$ columns of the ROI. At each position, a straight line is fitted to the part of $\mathcal E$ that is cropped by the windows by applying ordinary least squares optimization. An orientation difference that exceeds $5^\circ$ between lines fitted in neighboring overlapping windows indicates an obstacle} (Figure~\ref{fig:selectedexamples}(b--e))\checked{.}

\paragraph{Displacement}
\info{Verschobene gerade Linie}
\checked{In preparation, a reference line $\mathcal E_\mathrm{flat}$ was extracted on a planar ground. A vertical difference greater than $200\px$ between any point of the newly extracted line $\mathcal E$ and the reference line $\mathcal E_\mathrm{flat}$ at the same image column indicates a possible obstacle. This cue also detects a displaced trace that remains straight, including a parallel shift. Using image coordinates avoids propagating metric reconstruction errors into the detection decision. The relatively large threshold is intended to tolerate ordinary variations in the relative pose of the sensor and the observed floor.}
\subsection{Metric Reconstruction}
\label{sec:reconstruction}
\label{sec:dimensions}
\info{Linienpunkte geometrisch rekonstruieren}
\checked{Metric reconstruction uses the line points $\mathcal E$ provided by the selected extractor} (Section~\ref{sec:alarm}), \checked{expressed in full-image coordinates $\mathbf u$. We distinguish camera ($\mathrm C$), robot ($\mathrm R$) and tracker ($\mathrm T$) coordinate systems. Following} \citet{Rudolph2026Forum}, \checked{$\pframe{A}\in\mathbb R^3$ denotes a point in coordinate system $A$, $\phframe{A}$ its homogeneous representation, and $\Htf{A}{B}$ the homogeneous rigid transformation from coordinate system $B$ to coordinate system $A$. For each image point $\mathbf u$, the calibrated camera model provides the unit direction $\mathbf r(\mathbf u)$ of the corresponding line-of-sight in the camera coordinate system, accounting for lens distortion} \citep{Rudolph2026Forum,MVTecHALCON2511-misc}. \checked{The laser plane is calibrated by fitting it to laser
points reconstructed on calibration-target planes, using HALCON's \texttt{fit\_primitives\_object\_model\_3d}, yielding its unit normal $\mathbf n_L$ and offset $d_L$ in the camera coordinate system. Intersecting the line-of-sight with this plane gives the measured coordinates in the camera coordinate system:}
\begin{equation}
 \mathbf n_L^\top\pframe{C}+d_L=0,\qquad
 \pframe{C}=-\frac{d_L}{\mathbf n_L^\top\mathbf r(\mathbf u)}
 \mathbf r(\mathbf u).
 \label{eq:triangulation}
\end{equation}
\checked{The camera-to-robot calibration and the robot pose at acquisition time yield those points in the tracker coordinate system:}
\begin{equation}
 \phframe{T}=\Htf{T}{R}\Htf{R}{C}\phframe{C}.
 \label{eq:transform}
\end{equation}

\info{Unterbrechungen und Knicke lokalisieren}
\checked{An interruption is localized by interpolating between its reconstructed flank points at its image-column midpoint, estimating where the occluded floor trace would lie. A kink is localized using an extracted line point midway between the two fitted sections. Both positions are transformed to the tracker coordinate system. They represent the occluded background trace or the observed kink region, respectively, rather than the object's geometric center.}
% Separate assets assembled only in LaTeX.
\begin{figure*}[!t]
\centering
\subfigure[Lateral localization]{\includegraphics[width=.325\textwidth]{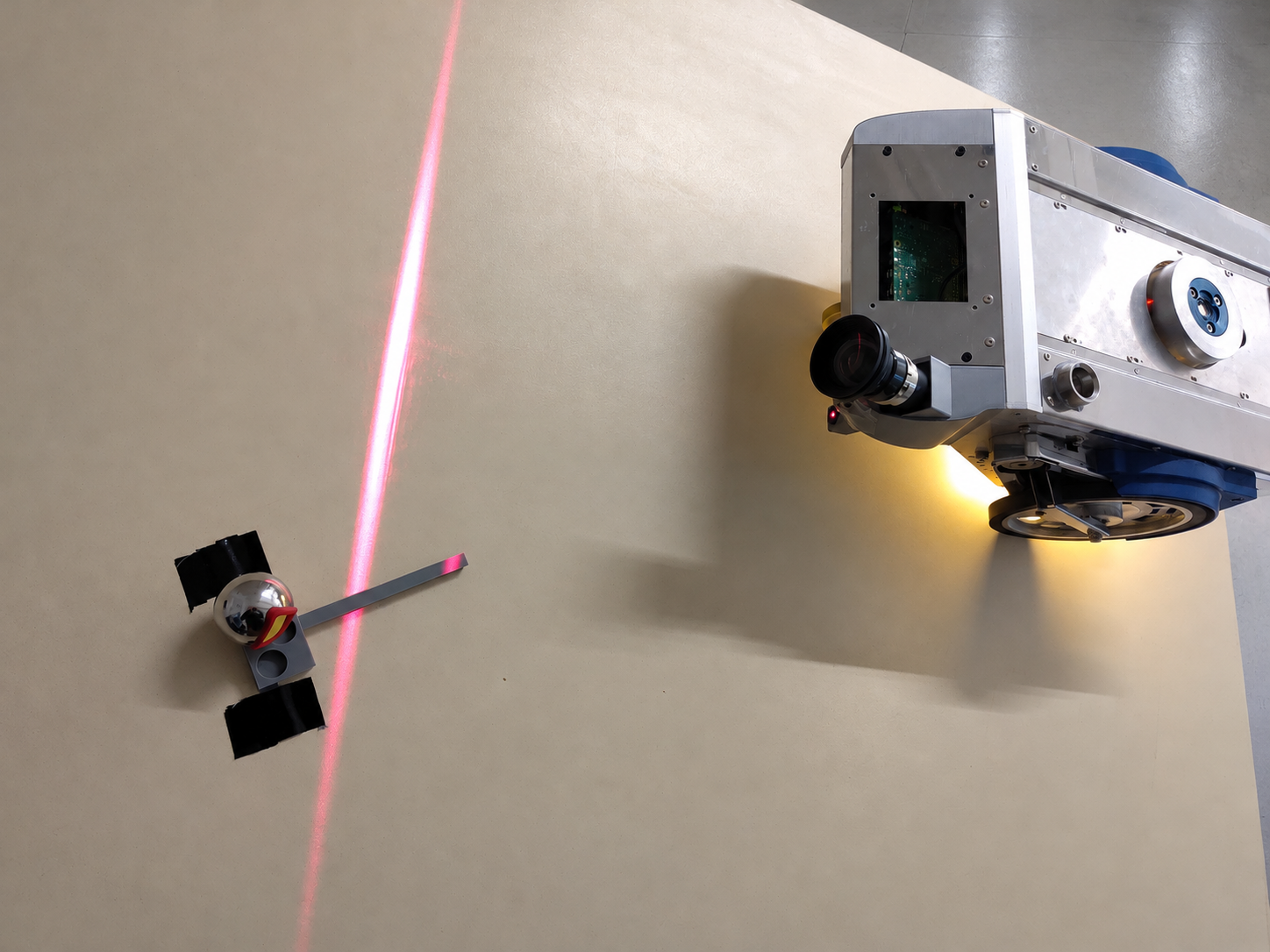}}\hfill
\subfigure[Wall-normal accuracy]{\includegraphics[width=.325\textwidth]{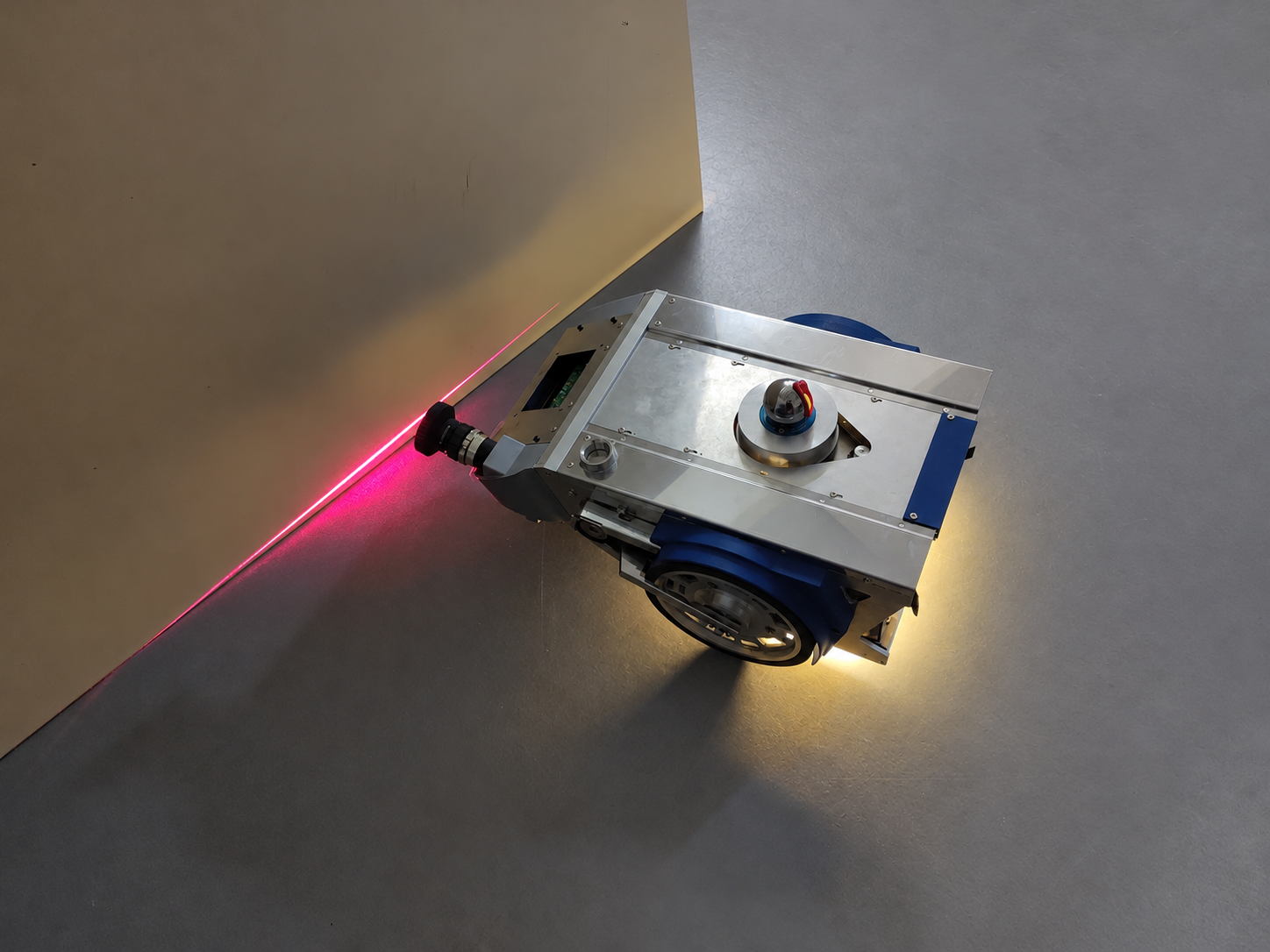}}\hfill
\subfigure[Small-probe detection]{\includegraphics[width=.325\textwidth]{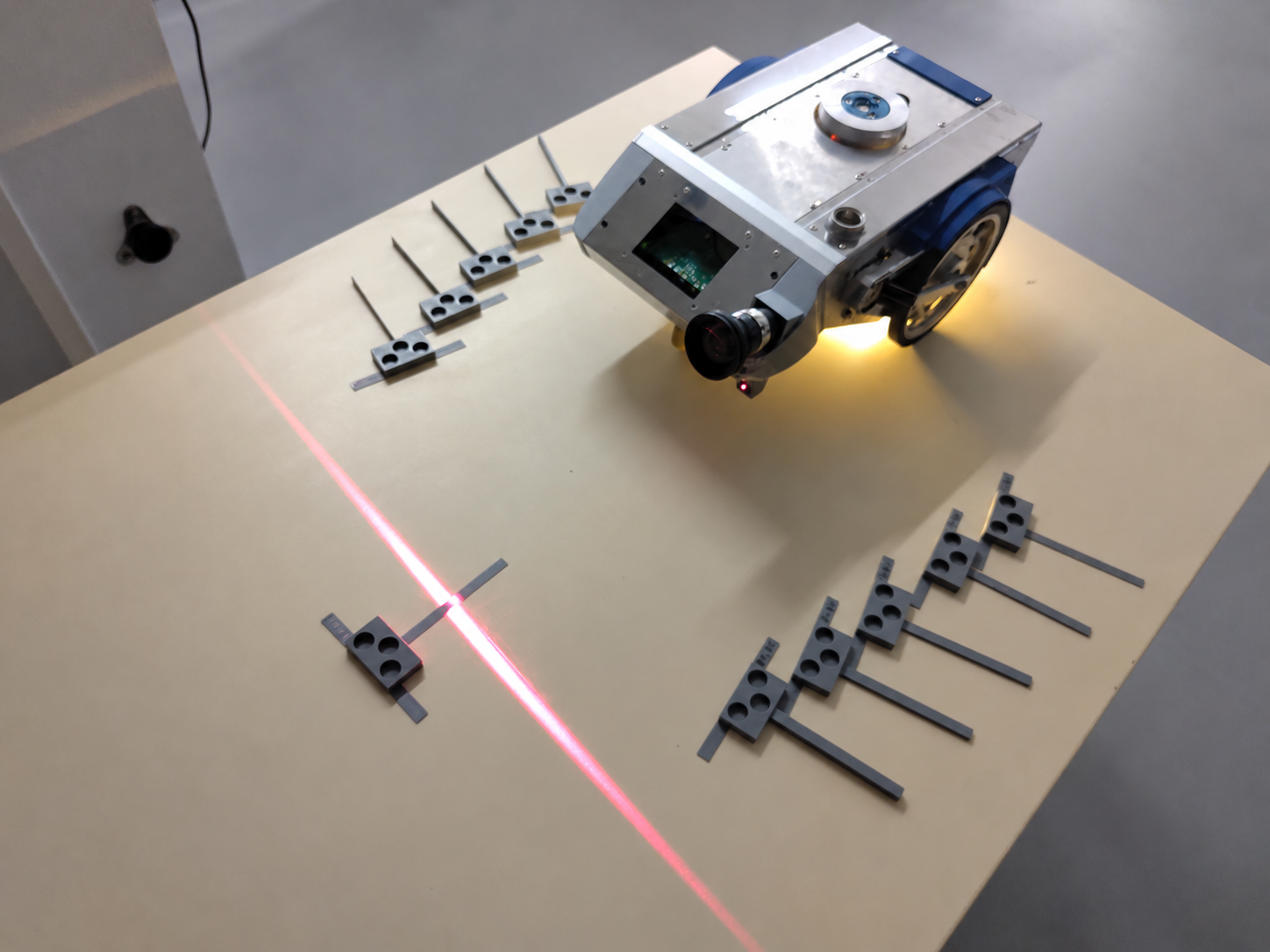}}
\caption{\textbf{Laboratory setups.} Photographs retouched for illustration only.}
\label{fig:laboratory-setups}
\end{figure*}

\section{Experiments}
\label{sec:experiments}
\label{sec:results}
\subsection{Hardware Setup}
\label{sec:setup}
\info{Sensorkopf.}
\checked{The sensing head combines a Raspberry Pi Camera Module 3 with a $75^\circ$ diagonal field of view, $4608\times2592$ pixels with a $1.4\,\mu\mathrm m$ pixel pitch} \citep{RaspberryPi} \checked{with a Picotronic LH650-16-5 line laser. The laser is specified as class 2, with a wavelength of $650\,\mathrm{nm}$, a $110^\circ$ fan angle and $16\,\mathrm{mW}$ total optical output distributed approximately Gaussian along the line by the projection optics} \citep{PicotronicLH650}. \checked{Geometric referencing uses the front camera and the tracker-referenced calibration described by} \citet{Rudolph2026Forum}. \checked{Obstacle detection exclusively uses the Raspberry Pi camera and the line laser} (Figure~\ref{fig:setup}).

\checked{Using a fixed focus setting, the camera is calibrated in HALCON \citep{MVTecHALCON2511-misc} with a polynomial model.}

\info{Referenztransfer.}
\checked{Geometric referencing $\Htf{R}{F}$ of the front camera $\mathrm F$ follows the laser-tracker-assisted camera-to-robot calibration of} \citet{Rudolph2026Forum}.\checked{ Here, a stationary HALCON calibration plate $\mathrm P$} \citep{MVTecHALCON2511-misc}, \checked{observed by both the front camera $\mathrm F$ and the sensing camera $\mathrm C$, transfers this reference:}
\begin{equation}
 \Htf{R}{C}=\Htf{R}{F}\Htf{F}{P}(\Htf{C}{P})^{-1}.
 \label{eq:reference}
\end{equation}

\info{Roboterpose.}
\checked{The Leica Absolute Tracker AT901} \citep{leicageosystemsLeicaAbsoluteTracker} \checked{observes a spherical retroreflector which is mounted on the robot. The reflector position defines the robot origin and the translation direction defines its heading. Tracker $Z$ is assumed vertical, with zero robot roll and pitch; these assumptions determine $\Htf{T}{R}$ for the laboratory tests.}

\subsection{Evaluation Settings}
\label{sec:configuration}
\info{Vergleichsvarianten.}
\checked{Laser line response preprocessing uses $\sigma=10\px$, $\sigma_b=72\px$ and $\sigma_x=100\px$. Gaussian extraction, i.e. the HALCON operator \texttt{lines\_gauss}, uses a scale of $\sigma_\ell=10\px$, low/high hysteresis thresholds of $0.01/0.05$ and a minimum contour length of $20\px$. CoG extraction, i.e. the HALCON operator \texttt{measure\_profile\_sheet\_of\_light} uses an intensity threshold of 120 for the preprocessed response image and 12 for the raw red channel. It should be noted that this variant is sensitive to the choice of the threshold. The detection ROI of $2880\times1166$ pixels, starting at full-image coordinates $(1728,1426)$, approximately covers the robot's wheel distance on the floor ahead.}

\info{Datengruppen.}
\checked{The dataset is divided into a development set for algorithm development and parameter selection, and obstacle-free in-distribution (ID) and obstactle-containing out-of-distribution (OOD) test sets for final evaluation. The development and ID test sets are drawn from the same image collection, covering several rooms and lighting conditions with screed flooring. The OOD test set was acquired in a separate corridor with stone flooring of a different surface texture.} 

% Numerical source: evaluation/verified/PAPER_TABLES_VERIFIED.md.
% Classification aggregate updated 14 Oct 2026; metric tables use native-line results updated 15 Oct 2026.
% Earlier single-pipeline tables, histograms and lighting bars are inactive.
% Experiment-specific protocols and results are paired below.
\subsection{Laboratory sensitivity}
\label{sec:sensitivityprotocol}
\label{sec:sensitivityresults}
\info{Kleine Hindernisse}
\checked{To assess the sensitivity to small obstacles, we test eleven probes with varying height or width} (Figure~\ref{fig:laboratory-setups}(c)). \checked{With both extraction methods, preprocessing enables detection of nine of eleven probes, including a $0.8\mm$-high probe and a $2.1\mm$-wide probe; the $0.8\mm$ and $1.1\mm$-wide probes remain undetected. These observations demonstrate sensitivity below the obstacle height motivating this study. On the raw red channel, both methods trigger on all eleven images, but visibly incorrect line associations prevent interpreting this as superior sensitivity.}

\info{Schwache Linien}
\checked{Deliberately dark images of a clear floor test whether preprocessing preserves a continuous laser trace as the recorded signal approaches the noise level} (Figure~\ref{fig:selectedexamples}(f))\checked{. We define} \textit{support} \checked{as the fraction of ROI columns reached continuously from the left ROI border, where a line point could be extracted within $10\px$ of a reference line. In the dark image, preprocessing increases support from $81\%$ to $98\%$ for Gaussian extraction and from $61\%$ to $97\%$ for CoG extraction} (Table~\ref{tab:verified-support}). \checked{In the very dark image, support remains limited to about $69\%$. These results apply to the stated parameter settings; further investigations indicate that the filtering parameters control the trade-off between weak-line continuity and sensitivity to small gaps.}
% Generated from evaluation/verified/PAPER_TABLES_VERIFIED.md.
\begin{table}[!htbp]
\centering\footnotesize
\setlength{\tabcolsep}{3pt}
\begin{tabular}{lrrrr}
\toprule
Clear scene & Resp-Gauss & Raw-Gauss & Resp-CoG & Raw-CoG\\
\midrule
Very dark image & 69\% & 69\% & 69\% & 51\%\\
Dark image & 98\% & 81\% & 97\% & 61\%\\
\bottomrule
\end{tabular}
\caption{\textbf{Continuous support from the left ROI border.} The very dark and dark images use exposures of $100\,\mu\mathrm{s}$ and $1\,\mathrm{ms}$, respectively, under unchanged ambient illumination.}\label{tab:verified-support}
\end{table}

\subsection{Metric accuracy and measurement availability}
\label{sec:metricprotocol}
\label{sec:metricresults}
\info{Fehlerstatistik}
\checked{Wall and lateral measurements evaluate metric accuracy against laser-tracker measurements in two complementary directions. For signed errors $e_i$, we report mean, root-mean-square error (RMSE), maximum absolute error, and sample count, which is defined as the number of reconstructed points on the wall or resolved probe placements, respectively.}

\info{Wandabstand}
\checked{Reconstructed distances are checked against a reference wall} (Figure~\ref{fig:laboratory-setups}(b)). \checked{Three reflector centers measured with the laser tracker define a plane parallel to the wall, with unit normal $\mathbf n_w$ toward the robot and offset $d_s$ in the tracker coordinate system. Correcting for the contact-sphere radius $r_s=19.05\mm$ gives the wall offset $d_w=d_s+r_s$. For each reconstructed point $\pframe{T}_i$, the signed distance to the reference wall is}
\begin{equation}
 e_{i}=\mathbf n_w^\top\pframe{T}_{i}+d_w.
 \label{eq:wall}
\end{equation}
\checked{All valid points from three images enter the pooled statistics, assessing the complete geometric chain along the wall normal. Both response variants achieve approximately $1.0\mm$ RMSE, compared with $33.4\mm$ for Raw-Gauss and $36.3\mm$ for Raw-CoG} (Table~\ref{tab:verified-wall}).
% Generated from evaluation/verified/PAPER_TABLES_VERIFIED.md.
\begin{table}[!htbp]
\centering\footnotesize
\setlength{\tabcolsep}{3pt}
\begin{tabular}{lrrrr}
\toprule
Variant & Points & Mean & RMSE & Max\\
\midrule
Resp-Gauss & 13824 & \cellcolor[HTML]{D7EBCC}$0.6$ & \cellcolor[HTML]{DAECCA}$1.0$ & \cellcolor[HTML]{E4EDC5}$2.1$\\
Raw-Gauss & 27165 & \cellcolor[HTML]{F19D9D}$12.4$ & \cellcolor[HTML]{F19D9D}$33.4$ & \cellcolor[HTML]{F19D9D}$131.7$\\
Resp-CoG & 13824 & \cellcolor[HTML]{D7EBCC}$0.6$ & \cellcolor[HTML]{DAECCA}$1.0$ & \cellcolor[HTML]{E5EDC5}$2.1$\\
Raw-CoG & 13824 & \cellcolor[HTML]{F19D9D}$-25.2$ & \cellcolor[HTML]{F19D9D}$36.3$ & \cellcolor[HTML]{F19D9D}$93.1$\\
\bottomrule
\end{tabular}
\caption{\textbf{Wall-normal errors in millimeters.} Max denotes the maximum absolute error. Colors show error magnitude on a shared scale from green at zero to red at or above $10\mm$.}\label{tab:verified-wall}
\end{table}

\info{Laterale Lokalisierung}
\checked{Seven probe placements test lateral localization accuracy} (Figure~\ref{fig:laboratory-setups}(a)). \checked{The laser tracker measures three reference positions on the probe $j$: a central position defining the horizontal center $\mathbf m_j$ and two rear positions defining the probe orientation. With horizontal unit normal $\mathbf v_j$ to its center line, oriented toward positive robot $Y$, the lateral error in the tracker coordinate system for the estimated interruption position $\pframe{T}_j$ is}
\begin{equation}
 e_{L,j}=\mathbf v_j^\top(\pframe{T}_j-\mathbf m_j).
 \label{eq:lateral}
\end{equation}
\checked{This measures distance normal to the probe center line. Only resolved positions enter the statistics. Both response variants resolve all seven placements, with lateral RMSEs of $1.0\mm$ for Resp-CoG and $2.3\mm$ for Resp-Gauss} (Table~\ref{tab:verified-lateral}). \checked{Raw-Gauss resolves five placements with $5.9\mm$ RMSE; Raw-CoG resolves none.}
% Generated from evaluation/verified/PAPER_TABLES_VERIFIED.md.
\begin{table}[!htbp]
\centering\footnotesize
\setlength{\tabcolsep}{3pt}
\begin{tabular}{lrrrr}
\toprule
Variant & Resolved & Mean & RMSE & Max\\
\midrule
Resp-Gauss & 7/7 & \cellcolor[HTML]{D6EBCD}$-0.5$ & \cellcolor[HTML]{E6EDC4}$2.3$ & \cellcolor[HTML]{FBEFBA}$4.5$\\
Raw-Gauss & 5/7 & \cellcolor[HTML]{F1EEBF}$3.4$ & \cellcolor[HTML]{FDE1B3}$5.9$ & \cellcolor[HTML]{FBD5AF}$6.6$\\
Resp-CoG & 7/7 & \cellcolor[HTML]{D8ECCB}$0.8$ & \cellcolor[HTML]{DAECCA}$1.0$ & \cellcolor[HTML]{E0ECC8}$1.6$\\
Raw-CoG & 0/7 & \cellcolor[HTML]{8B1E2D}\textcolor{white}{\textemdash} & \cellcolor[HTML]{8B1E2D}\textcolor{white}{\textemdash} & \cellcolor[HTML]{8B1E2D}\textcolor{white}{\textemdash}\\
\bottomrule
\end{tabular}
\caption{\textbf{Lateral errors in millimeters.} Colors follow Table~\ref{tab:verified-wall}; dark red marks unresolved values.}\label{tab:verified-lateral}
\end{table}

\subsection{Detection in realistic environments}
\label{sec:realisticprotocol}
\label{sec:realisticresults}
\info{Fehlalarme und Auslassungen}
\checked{Realistic images test the rate of misclassifications across the observed environments. Each image is labeled according to obstacle presence in the sensing region and contributes to the true-positive (TP), false-positive (FP), true-negative (TN) or false-negative (FN) count. Image error rate is $(\mathrm{FP}+\mathrm{FN})/N$, recall is $\mathrm{TP}/(\mathrm{TP}+\mathrm{FN})$, and false-positive rate is $\mathrm{FP}/(\mathrm{FP}+\mathrm{TN})$.}

\begin{figure}[!t]
\centering
\includegraphics[width=\columnwidth]{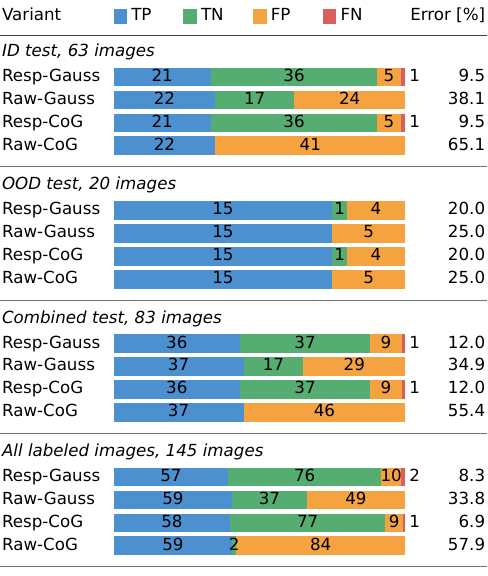}
\caption{\textbf{Image-level classification.} Segment widths show fractions within each block; numerals give counts, with zeros omitted.}\label{fig:verified-classification}
\end{figure}

\begin{figure*}[p]
\centering\input{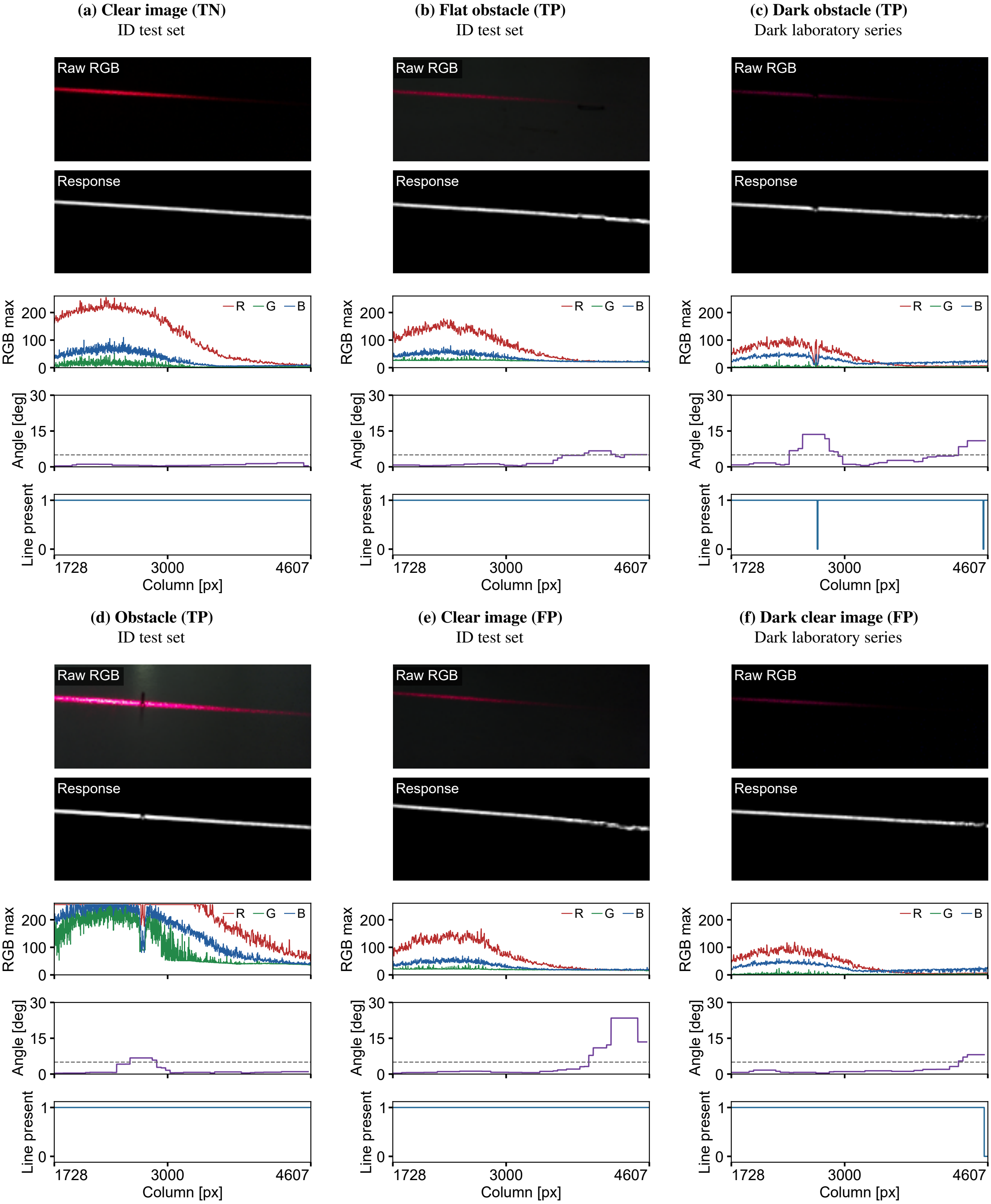}
\caption{\textbf{Selected Gaussian-extraction examples.} Each panel shows the raw RGB ROI and the corresponding response image. Below are raw RGB-column maxima, the maximum orientation difference between overlapping or touching line-fit intervals, and binary line presence; the last two profiles and TP/TN/FP labels refer to Resp-Gauss. Dashed lines mark the $5^\circ$ threshold. Panels (c,f) belong to the dark laboratory series, which is excluded from the classification aggregate.}
\label{fig:selectedexamples}
\end{figure*}

\checked{On combined test data, preprocessing reduces the error rate to $12.0\%$ with both extraction methods, compared to $34.9\%$ for Gaussian extraction and $55.4\%$ for CoG extraction on raw input} (Figure~\ref{fig:verified-classification}). \checked{This improvement primarily reflects fewer false alarms. Visual inspection shows that extraction from the raw red channel yields less complete lines where the laser signal is weak} (Figure~\ref{fig:selectedexamples}(b,c,e,f))\checked{. On the other hand, one more obstacle is missed due to the chosen filter settings.}
% Generated from evaluation/verified/PAPER_TABLES_VERIFIED.md.

\checked{All obstacle images in the OOD corridor are detected. One of five clear images is also classified correctly, showing that preprocessing enables discrimination in some cases, whereas raw input triggers detections in every image.}

\section{Discussion}
\label{sec:discussion}
\info{Beitrag der Vorverarbeitung}
The combined improvements in continuity, detection, and metric accuracy support preprocessing as a useful step before line exraction. This holds for both tested line extractors. Interruption and displacement cues have precedent in \citet{shih2025nearfieldperceptionsafetyenhancement}; the contribution here is the preservation of weak laser traces and their use for small-obstacle detection and tracker-referenced localization.
\relevance{Ordnet den methodischen Beitrag ein.}

\info{Sensitivitaet und Zuverlaessigkeit}
Weak-line sensitivity and reliable rejection of background responses remain competing requirements. Smoothing and normalization help retain weak traces, but noise, background responses and an inaccurate coarse fit can still produce missing or misplaced segments. The sensitivity-oriented settings therefore require a balance between missed obstacles and false alarms.
\relevance{Erklaert den zentralen Zielkonflikt.}

\info{Detektion und Lokalisierung}
Image-based detection separates obstacle sensitivity from the uncertainty of metric reconstruction. Localized positions represent the observed kink region or the occluded background trace. The wall and lateral experiments evaluate the accuracy of the complete sensing and referencing chain along the two dimensions covered by the laser plane.
\relevance{Klaert die Aussage der Positionen.}

\section{Conclusion}
\info{Gesamtbeitrag}
This work presents laser-line response preprocessing that improves obstacle detection with two established extraction methods, reducing the error rate on the combined test data from $55.4\%$ and $34.9\%$ to $12.0\%$. The experiments demonstrate sensitivity to small floor obstacles, which can then be localized in the tracker coordinate system using the existing robot reference. The low-cost camera--projector head thus supports the intended protection of a low-mounted tool. False positives may cause unnecessary stops or avoidance maneuvers, whereas even a few false negatives may leave the tool exposed to an obstacle. Improving generalizability and reliability requires broader data coverage and further parameter tuning, potentially including adjustments to exposure time or aperture to improve the recorded laser signal.

\FloatBarrier
% AUTHOR: Add verified funding/acknowledgements and final data/code availability
% statements here. Do not promise public release of private repositories.

\newpage
\section*{Acknowledgements}
\info{Foerderung}
This Project is supported by the Federal Ministry for Economic Affairs and Climate Action (BMWK) on the basis of a decision by the German Bundestag.

\info{Transparenz}
The authors used AI tools for language refinement and generation of scripts for statistical analysis and plotting. All setup and overview photographs in Figures~\ref{fig:setup} and~\ref{fig:laboratory-setups} were retouched to remove distracting background elements. The robot overview was additionally retouched to improve apparent sharpness and the visibility of the embossed lettering. These photographs serve illustration only and were not used to derive the reported measurements or detection results. All content was verified by the authors, who take full responsibility for the final manuscript.

\bibliography{bibliography}

@misc{MVTecHALCON2511-misc,
  author       = {{MVTec Software GmbH}},
  title        = {{MVTec HALCON}},
  year         = {2026},
  address      = {Munich, Germany},
  howpublished = {\url{https://www.mvtec.com/products/halcon}},
  note         = {Accessed 15 October 2026},
}

@misc{leicageosystemsLeicaAbsoluteTracker,
  author       = {{Leica Geosystems}},
  title        = {Leica {{Absolute Tracker AT901}} and {{PCMM}} Specs},
  year         = {2010},
}

@article{RudolphHaitzUlrich2026,
  author       = {Jan Andre Rudolph and Dennis Haitz and Markus Ulrich},
  title        = {A Novel Camera-to-Robot Calibration Method for Vision-Based Floor Measurements},
  journal      = {ISPRS Annals of the Photogrammetry, Remote Sensing and Spatial Information Sciences},
  year         = {2026},
  volume       = {XI-2-2026},
  pages        = {705--712},
  doi          = {10.5194/isprs-annals-XI-2-2026-705-2026},
}

@article{shih2025nearfieldperceptionsafetyenhancement,
  author       = {Li-Wei Shih and Ruo-Syuan Mei and Jesse Heidrich and Hui-Ping Wang and Joel Hooton and Joshua Solomon and Jorge Arinez and Guangze Li and Chenhui Shao},
  title        = {Near-Field Perception for Safety Enhancement of Autonomous Mobile Robots in Manufacturing Environments},
  journal      = {Manufacturing Letters},
  year         = {2026},
  volume       = {49},
  pages        = {1445--1456},
  doi          = {10.1016/j.mfglet.2026.08.050},
  eprint       = {2512.13561},
  archiveprefix= {arXiv},
  primaryclass = {cs.RO},
}

@article{Akamine2022,
  author       = {Akamine, Sota and Totoki, Shingo and Itami, Taku and Yoneyama, Jun},
  title        = {Real-time obstacle detection in a darkroom using a monocular camera and a line laser},
  journal      = {Artificial Life and Robotics},
  year         = {2022},
  volume       = {27},
  number       = {4},
  pages        = {828--833},
  doi          = {10.1007/s10015-022-00787-2},
}

@article{Fu2012,
  author       = {Fu, Guoqiang and Menciassi, Arianna and Dario, Paolo},
  title        = {Development of a low-cost active {3D} triangulation laser scanner for indoor navigation of miniature mobile robots},
  journal      = {Robotics and Autonomous Systems},
  year         = {2012},
  volume       = {60},
  number       = {10},
  pages        = {1317--1326},
  doi          = {10.1016/j.robot.2012.06.002},
}

@inproceedings{Ilstrup2008,
  author       = {Ilstrup, D. and Elkaim, G. H.},
  title        = {Low Cost, Low Power Structured Light Based Obstacle Detection},
  booktitle    = {IEEE/ION Position, Location and Navigation Symposium},
  year         = {2008},
  pages        = {771--778},
  doi          = {10.1109/PLANS.2008.4570069},
}

@article{Mitsuhashi2024,
  author       = {Mitsuhashi, Hayato and Itami, Taku},
  title        = {Obstacle feature point detection method for real-time processing by monocular camera and line laser},
  journal      = {Artificial Life and Robotics},
  year         = {2024},
  volume       = {29},
  number       = {4},
  pages        = {438--448},
  doi          = {10.1007/s10015-024-00965-4},
}

@misc{RaspberryPi,
  author       = {{Raspberry Pi Ltd.}},
  title        = {Camera Module 3: Product Brief},
  year         = {2024},
  howpublished = {\url{https://datasheets.raspberrypi.com/camera/camera-module-3-product-brief.pdf}},
  note         = {Product brief, June 2024. Accessed 8 October 2026},
}

@misc{Rudolph2026Forum,
  author       = {Rudolph, Jan A. and Kandemir, {\"O}yk{\"u} and Ulrich, Markus},
  title        = {Laser-Tracker-Assisted Camera-to-Robot Calibration for Mobile Robots},
  year         = {2026},
  howpublished = {\url{https://arxiv.org/abs/2609.27006}},
  eprint       = {2609.27006},
  archiveprefix= {arXiv},
  primaryclass = {cs.RO},
  note         = {To appear in the proceedings of Forum Bildverarbeitung 2026},
}

@article{Usinskis2025,
  author       = {U{\v{s}}inskis, V. and Dzedzickis, A. and Nekra{\v{s}}as, J. and Bu{\v{c}}inskas, V.},
  title        = {Autonomous Sewer Robot: A Laser Marker-Based Detection System},
  journal      = {Machines},
  year         = {2025},
  volume       = {13},
  number       = {5},
  pages        = {438},
  doi          = {10.3390/machines13050438},
}

@article{Zhao2020,
  author       = {Zhao, Congyang and Yang, Jianing and Zhou, Fuqiang and Sun, Junhua and Li, Xiaosong and Xie, Wentao},
  title        = {A Robust Laser Stripe Extraction Method for Structured-Light Vision Sensing},
  journal      = {Sensors},
  year         = {2020},
  volume       = {20},
  number       = {16},
  pages        = {4544},
  doi          = {10.3390/s20164544},
}

@article{Lindeberg1994ScaleSpace,
  author       = {Lindeberg, Tony},
  title        = {{Scale-space theory: a basic tool for analyzing structures at different scales}},
  journal      = {Journal of Applied Statistics},
  year         = {1994},
  volume       = {21},
  number       = {1--2},
  pages        = {225--270},
  doi          = {10.1080/757582976},
}

@article{Liu2026DistanceAware,
  author       = {Liu, Gaokun and Ma, Weihua and Qiu, Shaofeng and Wang, Bo and Tian, Kang},
  title        = {{Denoising-Adaptive Weighted Average Width Stripe Center Extraction Algorithm Based on Improved Hessian Matrix}},
  journal      = {Photonics},
  year         = {2026},
  volume       = {13},
  number       = {3},
  pages        = {269},
  doi          = {10.3390/photonics13030269},
}

@misc{NISTWeightedLeastSquares,
  author       = {{NIST/SEMATECH}},
  title        = {e-Handbook of Statistical Methods, Section 4.4.3.2: Weighted Least Squares},
  year         = {2012},
  doi          = {10.18434/M32189},
  note         = {April 2012 revision},
}

@article{Steger1998Lines,
  author       = {Steger, C.},
  title        = {{An unbiased detector of curvilinear structures}},
  journal      = {IEEE Transactions on Pattern Analysis and Machine Intelligence},
  year         = {1998},
  volume       = {20},
  number       = {2},
  pages        = {113--125},
  doi          = {10.1109/34.659930},
}

@misc{PicotronicLH650,
  author       = {{Picotronic GmbH}},
  title        = {{LH650-16-5(14x45)}: Line Laser Module, Article 70115369},
  year         = {2013},
  howpublished = {\url{https://media.picotronic.de/datasheets/LH650-16-5(14x45)-70115369.pdf}},
  note         = {Data sheet, revision 1. Accessed 8 October 2026},
}

@misc{LaserlineOpticsGuide,
  author       = {{Laserline Optics}},
  title        = {Buyer's Guide: {Powell} Lenses},
  year         = {n.d.},
  howpublished = {\url{https://laserlineoptics.com/pages/buyers-guide}},
  note         = {Manufacturer application guide. Accessed 15 October 2026},
}

@article{Shi2021StripeCharacteristics,
  author       = {Shi, Xiaoquan and Sun, Yazhou and Liu, Haitao and Bai, Linqi and Lin, Chonghao},
  title        = {Research on laser stripe characteristics and center extraction algorithm for desktop laser scanner},
  journal      = {SN Applied Sciences},
  year         = {2021},
  volume       = {3},
  number       = {3},
  pages        = {298},
  doi          = {10.1007/s42452-021-04309-w},
}

@incollection{FisherNaidu1996,
  author       = {Fisher, R. B. and Naidu, D. K.},
  title        = {A Comparison of Algorithms for Subpixel Peak Detection},
  booktitle    = {Image Technology},
  editor       = {Sanz, Jorge L. C.},
  year         = {1996},
  pages        = {385--404},
  publisher    = {Springer},
  address      = {Berlin, Heidelberg},
  doi          = {10.1007/978-3-642-58288-2_15},
}

@inproceedings{Naab2026FloorMarking,
  author       = {Naab, Christoph and Adrian, Robert and Bayer, Lazaro and Hoock, Mattis and Runge, Peter and Sinn, Sebastian and Harmening, Corinna},
  title        = {Automation of Measurements and Marking for Industrial Floor Grinding Using a Mobile Robot},
  booktitle    = {Contributions to International Conferences on Engineering Surveying},
  editor       = {Kop{\'a}{\v{c}}ik, Alojz and Kyrinovi{\v{c}}, Peter and Erd{\'e}lyi, J{\'a}n and Bure{\v{s}}, Ji{\v{r}}{\'i}},
  year         = {2026},
  pages        = {75--84},
  series       = {Springer Proceedings in Earth and Environmental Sciences},
  publisher    = {Springer},
  address      = {Cham},
  doi          = {10.1007/978-3-032-12070-0_7},
}

@misc{RITARobotics,
  author       = {{RITA Robotics}},
  title        = {The marking robot {RITA}},
  year         = {n.d.},
  howpublished = {\url{https://www.rita-robotics.de/}},
  note         = {Accessed 15 October 2026},
}
\end{document}